\documentclass[10pt,twocolumn,letterpaper]{article}

\usepackage{cvpr}              
\definecolor{cvprblue}{rgb}{0.21,0.49,0.74}
\usepackage[pagebackref,breaklinks,colorlinks,allcolors=cvprblue]{hyperref}

\def\confName{CVPR}
\def\confYear{2027}

\newif\ifincludeappendix
\includeappendixfalse
\title{RGB Anchors, Event Updates: High-Rate Streaming Metric Depth  with Geometry Foundation Models}

\author{TIANBO LIU$^{1}$, Muxin Liu$^{1}$, TAO WAN$^{2}$, Xiaojun Qi$^{1}$\\
$^{1}$University of Hong Kong (hku.hk) -- HK\\
$^{2}$Southern University of Science and Technology (sustech.edu.cn) -- CN
}

\begin{document}
\makeatletter
\g@addto@macro\@maketitle{%
 \begingroup
 \centering
 \includegraphics[width=\textwidth]{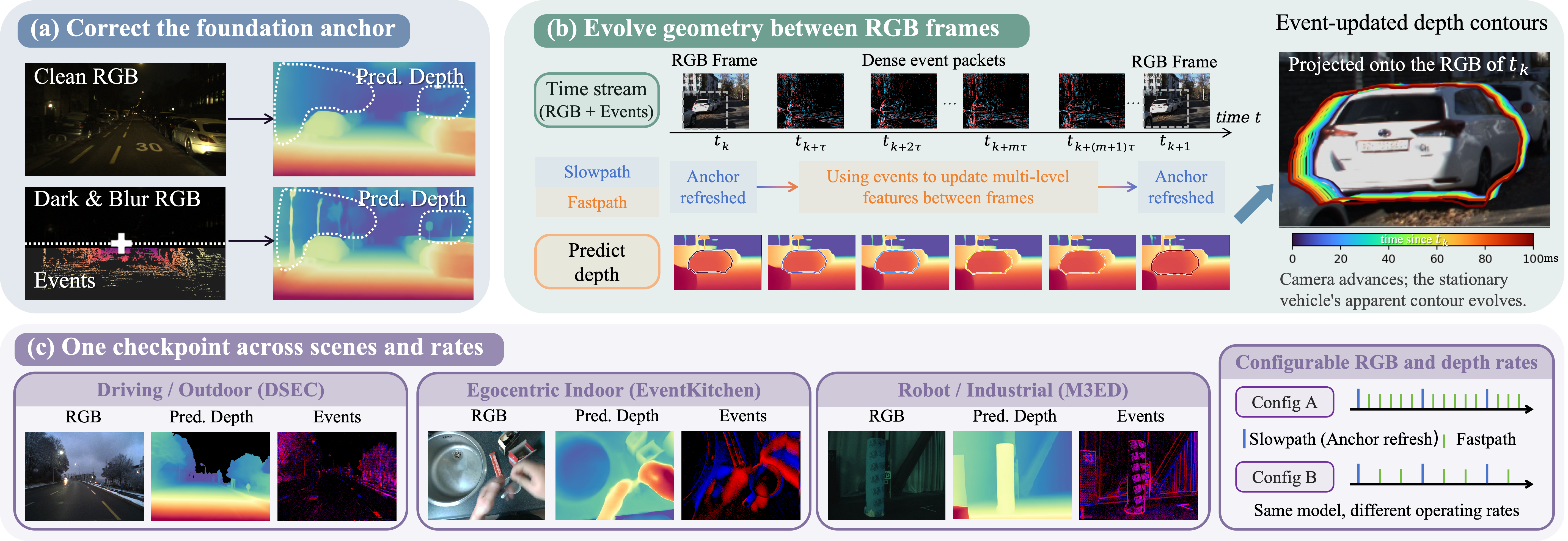}\par
 \captionof{figure}{One model for spatial event compensation (a), inter-frame
 geometry updates (b), and heterogeneous cameras and update schedules (c).}
 \label{fig:teaser}
 \endgroup
}
\makeatother
\maketitle

\begin{abstract}
Metric depth estimation supports autonomous driving and
robotic interaction, yet conventional RGB-based predic-
tions are tied to image acquisition, leaving temporal gaps
during rapid scene changes. Event streams provide com-
plementary observations between frames, but exploiting
them requires preserving the rich geometry priors acquired
through RGB pretraining. We introduce a framework that
uses events to continuously maintain pretrained RGB met-
ric geometry. At RGB timestamps, a SlowPath estab-
lishes temporally stabilized metric anchors and applies
gated event residuals to compensate for degraded visual ev-
idence. Between frames, a recurrent FastPath evolves the
anchored multi-scale features using incoming events with-
out re-executing the RGB encoder. Both pathways reuse the
same metric decoder, unifying spatial correction and tem-
poral updating through constrained residual adaptation,
endpoint feature supervision, and cross-rate consistency.
Event normalization and explicit time conditioning sup-
port heterogeneous cameras and configurable RGB anchor
and depth-query rates. A single checkpoint jointly trained
on DSEC, M3ED, and EventKitchen outperforms dataset-
specific baselines across all three benchmarks. Event com-
pensation further reduces AbsRel by up to 18.3\% under combined synthetic darkness and motion blur on DSEC.
Qualitative results on self-recorded sequences, obtained without adaptation to the new sensor pair, suggest partial transfer to an unseen RGB–event camera.

\end{abstract}

\section{Introduction}

Metric depth estimation provides absolute scene distances for autonomous driving, aerial navigation, and robotic manipulation~\citep{piccinelli2024unidepth,wofk2019fastdepth}. Conventional RGB-based estimators produce predictions at image timestamps, tying geometric updates to the RGB acquisition rate. However, rapid camera motion, moving obstacles, and dynamic interaction require timely geometry between consecutive frames~\citep{gehrig2021combining,liu2025high}. Increasing RGB acquisition rates raises bandwidth and computational demands, especially when each image requires an expensive encoder pass. RGB-based depth estimation is also vulnerable to extreme lighting, where underexposure and saturation obscure scene structure and weaken geometric cues~\citep{sun2025fuse} (see Fig. \ref{fig:teaser}). This motivates high-rate metric depth estimation that remains reliable when RGB observations are temporally sparse or degraded.

Event cameras record brightness changes asynchronously with high temporal resolution and low latency, complementing the spatially rich information in RGB images. Their wide dynamic range also allows them to retain useful brightness-change measurements under illumination conditions that degrade conventional images~\citep{gallego2020event}. Event streams can therefore support both geometry updates between RGB frames and spatial compensation for unreliable RGB observations. RAMNet~\citep{gehrig2021combining} and CFRNet~\citep{liu2025high} exploit this complementarity for recurrent depth prediction, but their task-specific architectures do not explicitly retain a pretrained RGB metric-geometry model. LiFR-Seg~\citep{wu2026lifr} propagates semantic features between frames. FUSE~\citep{sun2025fuse} uses foundation priors for frame-conditioned RGB--event depth estimation.

These advances motivate a more specific question: how can events extend a pretrained RGB geometry model~\citep{piccinelli2024unidepth,wang2026moge,liu2026foundationgeo} while preserving its metric-depth capabilities? Large-scale RGB pretraining supplies scene structure and metric calibration that are difficult to relearn from limited event-depth data. Moreover, temporal propagation depends on the starting RGB representation: errors caused by exposure failures or motion blur can carry into subsequent predictions. Two connected challenges therefore arise-- using events to correct unreliable RGB geometry at keyframes, and updating that geometry between frames without repeatedly executing the RGB encoder. Both operations should remain compatible with the pretrained model’s geometry representation and metric decoder. 

\begin{figure*}[t]
 \centering
 \includegraphics[width=0.92\textwidth]{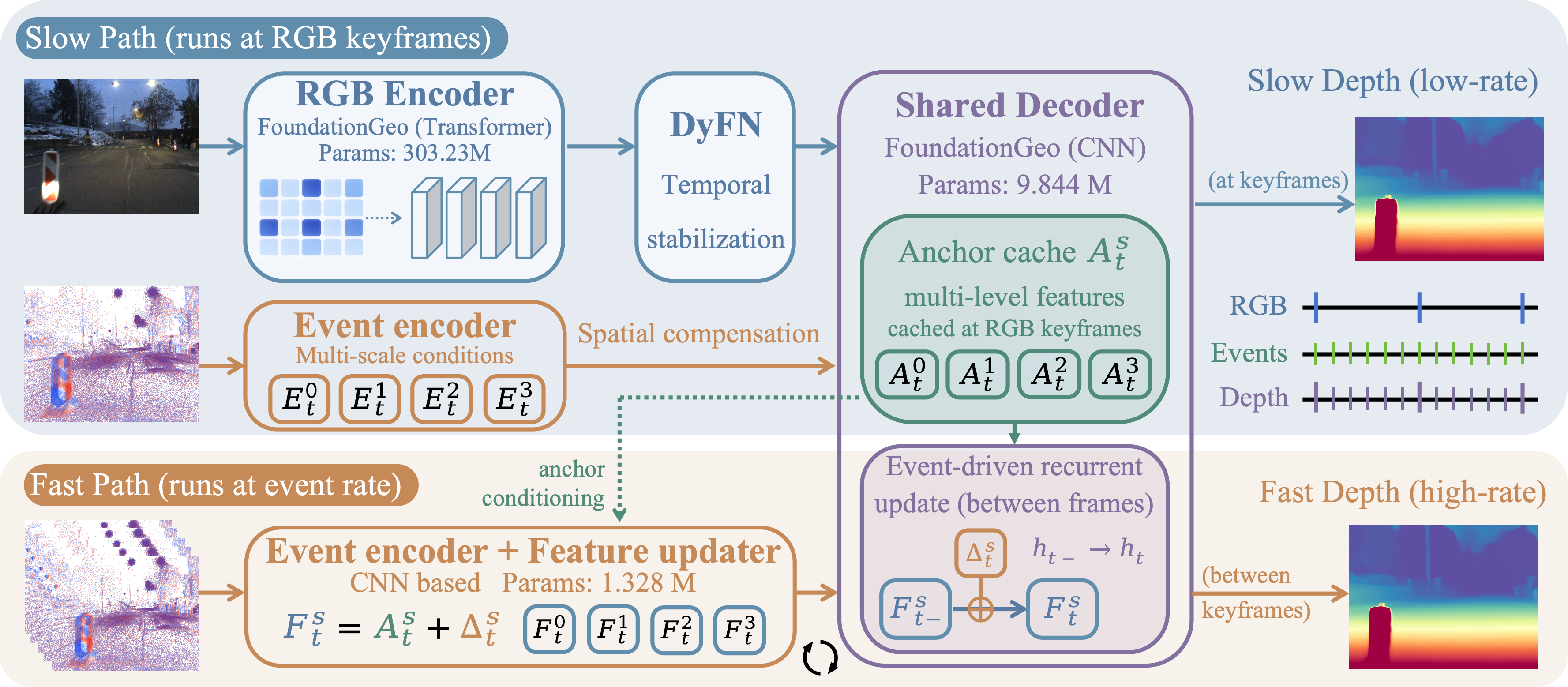}
 \caption{SlowPath constructs RGB geometry anchors with event-conditioned
 corrections; FastPath evolves their decoder inputs between keyframes.
 Both paths share the metric decoder and fusion weights.}
 \label{fig:overview}
\end{figure*}

We address these challenges through a SlowPath-- FastPath architecture that retains the RGB foundation pathway (Fig.~\ref{fig:overview}). At RGB timestamps, the SlowPath constructs a geometry anchor from foundation features stabilized using DyFN~\citep{lyu2026stabilizing}, then applies gated multi-scale event residuals to compensate for degraded visual evidence. Between frames, a recurrent FastPath uses incoming events to update the coarse geometry features and fine-scale conditions without re-executing the RGB encoder. Both pathways reuse the same metric decoder, connecting keyframe correction and inter-frame evolution within a common geometry representation. Endpoint feature supervision aligns FastPath rollouts with subsequent SlowPath anchors, while event normalization, time conditioning, and cross-rate consistency accommodate heterogeneous sensors and update intervals.

We jointly train a single checkpoint on DSEC, M3ED, and EventKitchen, covering driving, outdoor robotics, and egocentric indoor scenes. The unified model achieves AbsRel errors of 0.0800, 0.1685, and 0.0532, respectively, reducing AbsRel by 19.9\%, 12.6\%, and 30.7\% relative to the strongest dataset-specific baseline on each benchmark (Table~\ref{tab:unified}). Event compensation becomes more beneficial as RGB quality deteriorates, yielding up to an 18.3\% relative AbsRel reduction over the event-disabled counterpart under combined synthetic darkness and motion blur on DSEC (Fig.~\ref{fig:spatial_comp}). In causal streaming, the FastPath also achieves lower inter-frame AbsRel than RAMNet and CFRNet across all three datasets under matched one-tenth-interval update schedules, while retaining competitive accuracy with irregular query timestamps (Table~\ref{tab:streaming}).

Our contributions are threefold:
\begin{itemize}
    \item We formulate RGB–event streaming metric depth as the continuous maintenance of pretrained RGB geometry, retaining the foundation pathway at inference to establish metric anchors that events spatially correct and temporally update.
    \item We develop a shared-decoder SlowPath–FastPath architecture that unifies spatial event compensation and recurrent temporal updates within a multi-scale geometry representation, using constrained residual adaptation, endpoint feature supervision, and cross-rate consistency to support RGB-only, event-enhanced, and high-rate inter-frame metric depth estimation.
    \item We develop a single jointly trained RGB–event metric-depth model that outperforms dataset-specific baselines across three heterogeneous benchmarks, improves robustness to synthetic RGB degradation, and supports configurable RGB anchor and FastPath query rates to match camera sampling limits and compute budgets.
\end{itemize}

\section{Related Work}
\vspace{0.05in}\noindent\textbf{Geometry and depth foundation models.}
Monocular foundation models provide transferable geometric priors, from relative and metric depth~\citep{yang2024depth,piccinelli2024unidepth} to point maps and metric geometry~\citep{wang2025moge,wang2026moge}. FoundationGeo, our RGB backbone, factorizes metric geometry into an affine-invariant field and spatially varying calibration fields ~\citep{liu2026foundationgeo}.  Video Depth Anything introduces clip-level temporal consistency~\citep{chen2025video}, while DyFN causally stabilizes streaming foundation features through recurrent feature-statistic normalization~\citep{lyu2026stabilizing}.  We build on DyFN-stabilized FoundationGeo features as metric anchors and learn how events correct and update them.

\vspace{0.05in}\noindent\textbf{Event-based monocular depth.}
Event-only depth has progressed from recurrent convolutional and transformer models~\citep{hidalgo2020learning,liu2024event} to foundation-guided distillation and pretraining~\citep{bartolomei2025depth,zhu2025depth,chen2026scaling}. These methods transfer image knowledge into an event-only predictor.  For a hybrid camera, we instead retain the pretrained RGB pathway as the source of static appearance, global geometry, and metric calibration, using events as sparse evidence of unreliable or changing geometry rather than asking an event branch to reproduce the full foundation prior.

\vspace{0.05in}\noindent\textbf{RGB--event multimodal depth.}
RAMNet fuses frames and events through a recurrent asynchronous state, while CFRNet coordinates cross-frame-rate streams for high-rate depth ~\citep{gehrig2021combining,liu2025high}.  Other methods study spatial reliability, cross-modal dependencies, depth hypotheses, asymmetric encoders, or foundation-based fusion~\citep{pan2024srfnet,devulapally2024multi,liu2026depth,jing2026aimdepth,sun2025fuse}. Unlike these task-specific multimodal predictors, we preserve a pretrained metric-geometry model: events correct its RGB anchor and update the same multi-scale state between frames through a shared decoder.

\vspace{0.05in}\noindent\textbf{Slow--fast, asynchronous, and high-rate inference.}
Slow--fast and asynchronous architectures separate spatial processing from high-rate temporal updates in RGB and event vision~\citep{feichtenhofer2019slowfast,hamaguchi2023hierarchical,li2025asynchronous,wan2026lifr}. TimeLens-XL~\citep{ma2024timelens} uses events and two endpoint RGB images for non-causal frame interpolation, whereas our inter-frame depth updates use only past RGB and events observed up to the query time. AsyncMDE also adopts a slow--fast design for foundation-based depth ~\citep{ma2026asyncmde}, but its fast updates consume high-rate RGB frames, whereas our inter-frame updates are driven solely by events.

\providecommand{\pending}[1]{{\color{red}\textbf{[TO FILL: #1]}}}
\providecommand{\pnum}{{\color{red}--}}
\providecommand{\paperfigplaceholder}[2]{%
  \fbox{\parbox[c][#1][c]{0.95\linewidth}{\centering\small\color{red}#2}}}



\section{Method}
\label{sec:method}

\subsection{Overview: Maintaining Foundation Geometry}
\label{sec:method_overview}
Given RGB keyframes $I_k$ at $t_k$ and events
$\mathcal E=\{(x_i,y_i,t_i,p_i)\}$, we predict metric depth causally at
RGB timestamps and intervening queries. Figure~\ref{fig:overview} connects
two operations on one geometry interface: SlowPath establishes an anchor;
FastPath recurrently updates its decoder inputs between RGB observations.

FoundationGeo's upsampling decoder has four levels $L_0$--$L_3$, ordered
from coarse to fine. At RGB timestamp $t_k$, SlowPath constructs the bank
$\mathbf A_{t_k}=\{A_{t_k}^s\}_{s=0}^3$, with RGB geometry at $L_0$ and
event conditions at $L_1$--$L_3$. The bank $\mathbf A_t$ stays fixed
between RGB refreshes while $\mathbf F_t=\{F_t^s\}_{s=0}^3$ evolves.
Cached context $\mathcal C_k$ retains the remaining RGB features,
camera/metric metadata, and RGB-quality cues. At an RGB arrival, we set
$\mathbf F_{t_k}=\mathbf A_{t_k}$ and initialize recurrent memory
$h_{t_k}=H_{\rm init}(A_{t_k}^0)$. All modes use the same decoder and fusion:
\begin{equation}
 \widehat D_t=\mathcal G_\psi
 (\mathcal C_k,\mathbf F_t;p_t,M_t^{1:3}),
 \label{eq:shared_decoder}
\end{equation}
where $p_t$ and $M_t^s$ indicate current event presence and spatial support.
The RGB encoder runs only at refreshes; each requested
depth executes the shared decoder. Thus RGB-only, event-enhanced, and
inter-frame predictions retain a common geometry representation and metric
output head.

\subsection{SlowPath: Foundation Anchoring and Spatial Compensation}
\label{sec:method_slowpath}
At RGB timestamps $t=t_k$, FoundationGeo~\cite{liu2026foundationgeo} supplies pretrained geometry and
metric calibration; causal DyFN~\cite{lyu2026stabilizing} stabilizes its
coarse $L_0$ feature $A_t^0$ using RGB history and feature statistics. We retain
its normalized view-plane coordinates and metric decoding pathway, then
introduce event evidence where RGB exposure or blur degrades observations.

Event counts undergo joint normalization and logarithmic compression before
alignment to decoder grids, reducing sensitivity to raw activity differences
across sensors. At $t=t_k$, the SlowPath event encoder extracts a four-scale
pyramid $\{E_t^s\}_{s=0}^3$. The default configuration forms
$A_t^s=M_t^s\odot E_t^s$ at $L_1$--$L_3$ while keeping $A_t^0$
RGB-derived; $L_0$ injection via $E_t^0$ is evaluated in
Table~\ref{tab:slowpath-ablations}. For decoder feature $\bar u_t^s$, projected RGB/event features,
their interactions, event energy $\rho_t^s$, and RGB-quality cues $Q_t^s$
form $\phi_t^s$. Support- and quality-aware correction is
\begin{equation}
 \begin{aligned}
 g_t^s&=p_t M_t^s\odot\sigma(H_g^s(\phi_t^s)),\\
 \widetilde u_t^s&=\bar u_t^s+
 g_t^s\odot\mathcal R_s(\bar u_t^s,A_t^s).
 \end{aligned}
 \label{eq:slow_injection}
\end{equation}
Here $Q_t^s$ describes local exposure, clipping, and luminance;
the projected features $u_t^s=P_u^s(\bar u_t^s)$ and
$e_t^s=P_e^s(A_t^s)$ form the gate input
$\phi_t^s=[u_t^s,e_t^s,|u_t^s-e_t^s|,u_t^s\odot e_t^s,\rho_t^s,Q_t^s]$.
Feature differences and products expose cross-modal discrepancy and
agreement, while activity and quality cues condition spatial reliability.
Joint RGB/event features predict FiLM parameters $\gamma,\beta$ and an
additive proposal $a$, giving the bounded residual
\begin{equation}
 \begin{aligned}
 \mathcal R_s={}&\eta_f\bigl(\bar u_t^s\odot\tanh\gamma
               +r_\epsilon(\bar u_t^s)\tanh\beta\bigr)\\
              &+\eta_r r_\epsilon(\bar u_t^s)\tanh a.
 \end{aligned}
 \label{eq:slow_residual}
\end{equation}
Here $r_\epsilon$ is the detached RMS with a positive floor, and
$\eta_f,\eta_r$ control FiLM and additive amplitudes. Scaling the proposals
in decoder-feature units keeps the correction interface consistent across
feature levels.
Zero-initialized output heads start from identity fusion, and support masks
recover the corresponding RGB-only branch when events are absent. These
controls learn spatial compensation without replacing foundation features.
The full gate and residual parameterization is provided in the supplementary material.

\subsection{FastPath: Recurrent Event-Driven Geometry Updates}
\label{sec:method_fastpath}
\begin{figure}[t]
 \centering
 \includegraphics[width=\linewidth]{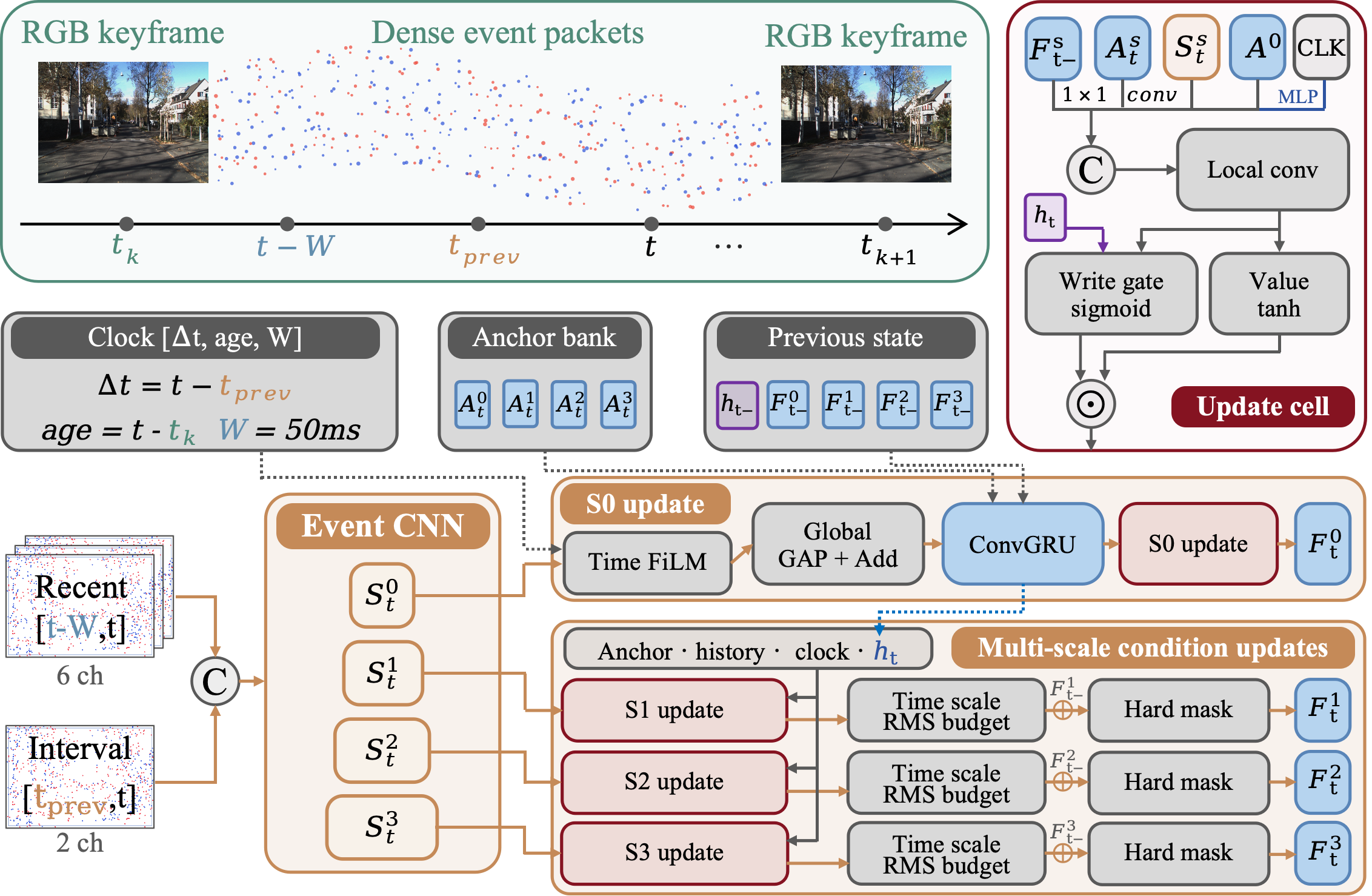}
 \caption{FastPath updates coarse geometry recurrently and writes local
 increments to fine decoder conditions.
 Hard-support masking clears unsupported fine-state cells.}
 \label{fig:fastpath}
\end{figure}

\vspace{0.05in}\noindent\textbf{Sensor and time conditioning.}
FastPath has a separate event encoder producing $S_t^s$, using the same
normalization/alignment convention. Each update combines a recent context
window $[t-W,t]$ ($W=50$\,ms) with events since the preceding query
$t^-=t_{\rm prev}$.
Their jointly encoded counts preserve local context and interval evidence.
The input packs three recent bins and one interval bin per polarity,
giving six recent-context channels and two interval channels. Positive and
negative counts are accumulated separately before joint normalization and
compression, preserving polarity-specific spatial evidence.
The clock contains $\Delta t=t-t_{\rm prev}$, anchor age $t-t_k$, and $W$; its
encoding $c_t$ conditions coarse features through Time FiLM and fine updates
through local cells. A global pooled event summary additionally informs
the coarse branch. Using physical time separates context duration from
query spacing, allowing one model to serve different update schedules.

\vspace{0.05in}\noindent\textbf{Coarse memory and local residuals.}
The fixed anchor and preceding state condition coarse recurrent evolution:
\begin{align}
 h_t&=\operatorname{ConvGRU}
 ([\widetilde S_t^0,P_A(A_t^0)+P_F(F_{t^-}^0)],h_{t^-}),
 \label{eq:convgru}\\
 F_t^0&=F_{t^-}^0+\alpha_t p_t\mathcal V_0(h_t,A_t^0),
 \qquad \alpha_t=\Delta t/T_b .
 \label{eq:s0_update}
\end{align}
Here $T_b$ is the RGB frame update interval, and $\mathcal V_0$ is a
gated, RMS-bounded write.
Specifically, $\mathcal V_0=b_0r_\epsilon(A_t^0)
\sigma(H_g^0(h_t))\odot\tanh(H_v^0(h_t))$, where
$r_\epsilon(X)=\max(\operatorname{RMS}(X),\epsilon)$ uses a detached
scale and $\epsilon=10^{-3}$. The write gate selects how much of the
bounded value proposal is added to the previous geometry state.
Unlike direct feature prediction, this update preserves preceding geometry
and learns its change. At each fine scale $s=1,2,3$, a local cell combines
$F_{t^-}^s,A_t^s,S_t^s$, resized $A_t^0$, and $c_t$ into $v_t^s$:
\begin{equation}
 \begin{aligned}
 d_t^s&=b_s R_t^s\sigma(H_g^s[v_t^s,\operatorname{Resize}(h_t)])
          \odot\tanh(H_v^s(v_t^s)),\\
 F_t^s&=M_t^s\odot(F_{t^-}^s+\alpha_t d_t^s).
 \end{aligned}
 \label{eq:cond_update}
\end{equation}
The value head predicts local content; coarse memory controls its write gate.
The budget $R_t^s$ is the detached maximum RMS of the previous condition,
anchor condition, and current event observation, floored at $10^{-3}$.
This scales local writes to the feature magnitude at each decoder level.
Hard support clears
unsupported fine-state cells, including stored history, while coarse memory
remains spatially unmasked, yielding the net inter-query state update
$\Delta_t^s=F_t^s-F_{t^-}^s$. Empty packets suppress the coarse increment.

Current event masks and feature energy are refreshed for shared decoding,
while RGB-quality cues stay cached. The approximately $303$M-parameter RGB
transformer encoder runs only when an RGB frame refreshes
$\mathcal C_k,\mathbf A_t$ and reinitializes FastPath state. Between frames,
inference uses the CNN-based event encoder/updater and shared decoder,
with approximately $11$M parameters on this execution path. State updates
and decoder queries can be scheduled separately, keeping the large
transformer at RGB cadence and facilitating deployment under different
sensing and compute budgets. Full clock encoding, write budgets, and
state handling are provided in the supplementary material.

\subsection{Learning Spatial Correction and Rate-Consistent Updates}
\label{sec:method_training}
We first adapt the RGB foundation pathway and DyFN to metric depth, then
freeze them and train SlowPath event compensation under RGB exposure/blur
augmentation. Finally, we freeze the entire SlowPath, including decoder and
fusion, and train the FastPath event encoder, initializer, and updater.
This preserves one decoder interface across spatial and temporal learning.
RGB adaptation combines masked metric log-depth, SILog, and multi-scale
log-gradient objectives with weights $1$, $0.5$, and $0.25$, together with
temporal-scale regularization. Event compensation uses the same metric
targets while exposing the model to degraded RGB and synchronized events.

\begin{figure}[t]
 \centering
 \includegraphics[width=\linewidth]{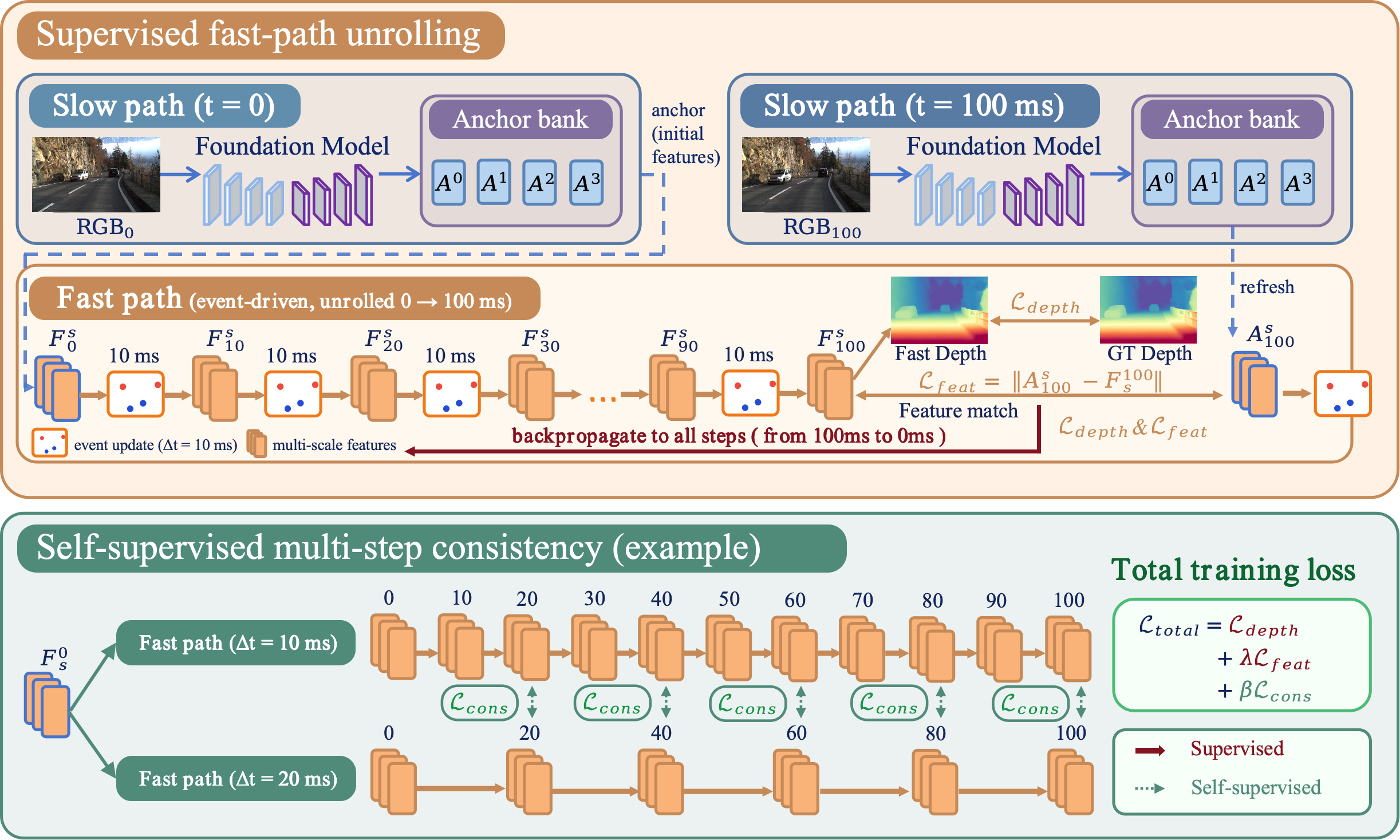}
 \caption{FastPath training with endpoint SlowPath supervision and consistency
 across update schedules.
 Endpoint RGB is available only to the frozen training teacher.}
 \label{fig:training}
\end{figure}

FastPath training holds the initial anchor across two RGB intervals and
unrolls both a $10$\,ms reference schedule and variable-step schedules.
At endpoints $T$, a frozen SlowPath teacher observes endpoint RGB and events
to produce $\overline{\mathbf A}_T$; endpoint RGB is unavailable to the
student rollout. Figure~\ref{fig:training} shows a $100$\,ms example:
the state starts at $F_s^0=\mathbf A_{t_k}$, evolves through
$F^{10},\ldots,F^{100}$, and matches $F^{100}$ to the endpoint target
$F_s^{100}=\overline{\mathbf A}_T$. Sparse metric GT supervises depth, while
$\mathcal L_{\rm feat}$ matches student states to teacher anchors using
RMS-normalized Smooth-L1 across coarse and fine scales:
\begin{equation}
 d(X,Y)=\operatorname{SmoothL1}\!\left(
 \frac{X}{\operatorname{sg}(r_\epsilon(Y))},
 \operatorname{sg}\!\left(\frac{Y}{r_\epsilon(Y)}\right)\right),
 \label{eq:feature_distance}
\end{equation}
where the matching loss uses $\epsilon=10^{-4}$. The feature distance
$d_{\mathcal F}$ combines coarse matching with the average over the three
fine conditions. Its detached teacher scale makes supervision comparable
across feature levels, while gradients train the student state throughout
the rollout. Matching decoder
inputs lets the updater learn changes in the foundation representation
while retaining the same metric decoding pathway. Different query schedules
reach the same physical endpoints through different numbers of recurrent
writes; at their common timestamps $\mathcal Q$, we additionally enforce
\begin{equation}
 \mathcal L_{\rm cons}=\frac{1}{|\mathcal Q|}\sum_{t\in\mathcal Q}
 d_{\mathcal F}(\mathbf F_t^{\rm var},
               \operatorname{sg}(\mathbf F_t^{\rm ref})),
 \label{eq:cross_rate}
\end{equation}
where $d_{\mathcal F}$ is the same normalized feature distance and
$\operatorname{sg}$ stops gradients. Both schedules retain endpoint
supervision; only the consistency target is detached. The objective is
\begin{equation}
 \mathcal L_{\rm total}=\mathcal L_{\rm depth}
 +\lambda\mathcal L_{\rm feat}+\beta\mathcal L_{\rm cons}
 +\mathcal L_{\rm geo},
 \label{eq:loss_fast}
\end{equation}
with auxiliary shape, normal, and temporal-change supervision in
$\mathcal L_{\rm geo}$. These terms have weights $0.10$, $0.05$, and
$0.02$, respectively. Shape matching removes the per-image mean of the
log-depth residual; normal matching uses common camera intrinsics and
teacher-valid neighborhoods. Shape and normal targets cover holes outside
the sparse GT mask. Temporal matching supervises endpoint-to-endpoint
log-depth changes using GT where both endpoints are labeled and detached
teacher predictions where both are unlabeled. Thus sparse metric labels
anchor depth while teacher geometry provides complementary spatial and
temporal supervision. Together, explicit time conditioning and
$\mathcal L_{\rm cons}$ align recurrent feature rollouts across query rates.
The loss definitions and stage-specific settings are detailed in the
supplementary material.

\begin{table*}[t]
 \centering
 \caption{Unified metric-depth comparison
 (AbsRel$\downarrow$ / RMSE$\downarrow$ / $\delta_1\uparrow$).
 Ours uses one jointly trained checkpoint; specialists are trained
 separately for each dataset.}
 \label{tab:unified}
 \scriptsize
 \setlength{\tabcolsep}{3pt}
 \resizebox{\textwidth}{!}{%
 \begin{tabular}{llc ccc ccc ccc}
 \toprule
 & & & \multicolumn{3}{c}{DSEC} & \multicolumn{3}{c}{M3ED}
       & \multicolumn{3}{c}{EventKitchen}\\
 Method & Training & Models & AbsRel & RMSE & $\delta_1$
        & AbsRel & RMSE & $\delta_1$ & AbsRel & RMSE & $\delta_1$\\
 \midrule
 FoundationGeo & Pretrained & 1 & 0.1117&4.6951&0.8943&0.3641&5.0208&0.5027&0.3953&0.3069&0.3623\\
 RAMNet & Specialist & 3 & 0.1858&6.1173&0.7103&0.2952&6.3480&0.4966&0.1785&0.2054&0.7469\\
 CFRNet & Specialist & 3 & \underline{0.0999}&\underline{3.9034}&\underline{0.9043}&\underline{0.1927}&\underline{3.4827}&\underline{0.7859}&\underline{0.0768}&0.1152&0.9463\\
 HAFUNet~\cite{zhang2025hafunet} & Specialist & 3 & 0.1304&4.7840&0.8292&0.2593&5.6580&0.5451&0.0793&\underline{0.1070}&\underline{0.9485}\\
 \midrule
 Ours & Joint RGB+E & 1 & \textbf{0.0800}&\textbf{3.3106}&\textbf{0.9417}&\textbf{0.1685}&\textbf{3.260}&\textbf{0.7862}&\textbf{0.0532}&\textbf{0.0932}&\textbf{0.9889}\\
 \bottomrule
 \end{tabular}}
\end{table*}

\begin{figure*}[t]
 \centering
 \includegraphics[width=\textwidth]{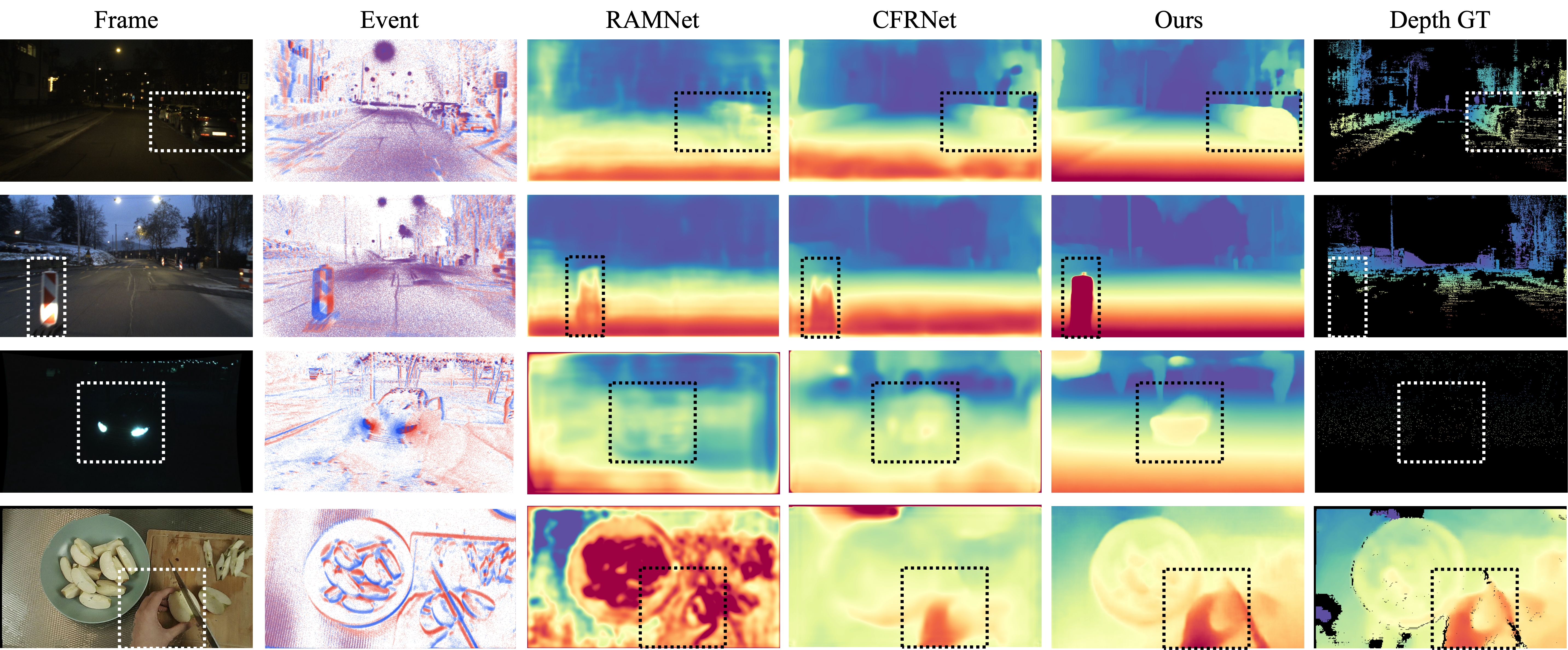}
 \caption{Qualitative depth comparison on DSEC, M3ED, and EventKitchen using
 one unified checkpoint. Blue boxes highlight structural details.}
 \label{fig:qual_comp}\end{figure*}

\begin{figure}[t]
 \centering
 \includegraphics[width=0.85\linewidth]{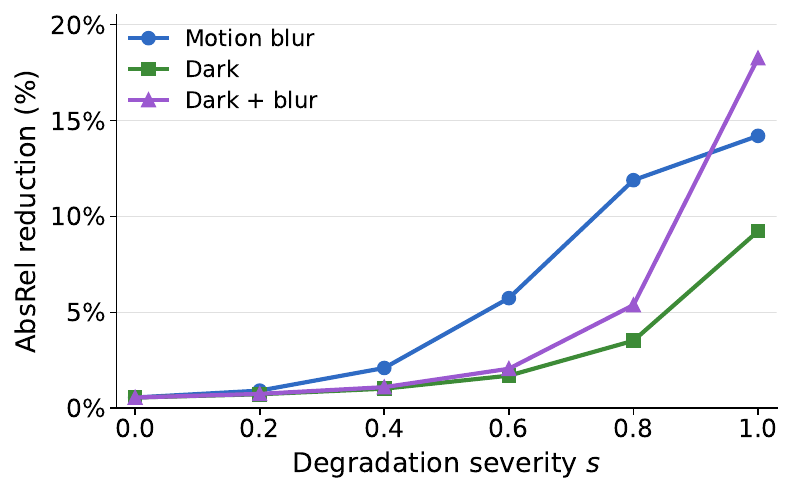}
 \caption{Relative AbsRel reduction from event correction under increasing
 RGB degradation on DSEC. Gains are largest for combined darkness and blur.}
 \label{fig:spatial_comp}
\end{figure}

\section{Experiments}
\label{sec:experiments}

\subsection{Experimental Setup}
\label{sec:experimental-setup}
\vspace{0.05in}\noindent\textbf{Data and training.}
One checkpoint is jointly trained on DSEC~\cite{gehrig2021dsec},
M3ED~\cite{chaney2023m3ed}, and EventKitchen~\cite{feng2026cooking}.
Their aligned RGB--depth pair intervals $\Delta_d$ are $100$, $200$, and
approximately $66.7$\,ms, respectively. We use the CFRNet DSEC
split~\cite{liu2025high}, the M3ED split of
Messikommer~\etal~\cite{messikommer2023data}, and the official EventKitchen
split. Events and depth are aligned to RGB at $640\times360$ with updated
intrinsics. Training uses AdamW on $8\times$ RTX 3090 GPUs with the three
stages in Sec.~\ref{sec:method_training}; schedules and reproduction details
are provided in the supplementary material.

\vspace{0.05in}\noindent\textbf{Optimization.}
We sample $48{,}000$ clips per epoch with DSEC:M3ED:EventKitchen weights
$0.36:0.36:0.28$, using mixed precision, weight decay $10^{-4}$, and
gradient clipping at $1.0$. The RGB stage trains for $30$k steps on
$8$-frame clips at learning rate $1.5\times10^{-4}$, with a $0.1\times$
backbone multiplier. Event compensation trains for $6$k steps at
$2\times10^{-4}$ with cosine decay. FastPath uses a $1$k-step endpoint
warmup at $2\times10^{-4}$, followed by $6$k variable-step unrolling steps
at $10^{-4}$, with the trained SlowPath frozen throughout.

\vspace{0.05in}\noindent\textbf{Baselines and scoring.}
Streaming comparisons use RAMNet~\cite{gehrig2021combining} and
CFRNet~\cite{liu2025high} under the same slow--fast RGB--event setting.
HAFUNet~\cite{zhang2025hafunet} provides a frame-time fusion reference. We train the official implementations from scratch on our aligned
data separately for each dataset; FoundationGeo is a pretrained reference. For RGB-degradation evaluation, Event-on/off use the
same joint checkpoint, with events omitted for Event-off. We report metric AbsRel,
RMSE, and $\delta_1$ without median scaling, over GT ranges $(4.59,50)$\,m,
$(0.1,80]$\,m, and $(0.05,5]$\,m for DSEC, M3ED, and EventKitchen.
Bold and underlined values denote the best and second-best results per
metric column; ties share a rank.

\vspace{0.05in}\noindent\textbf{Causal streaming protocol.}
Each rollout starts from the RGB anchor at $t_0$ and uses only events until
$t_2$, without RGB refresh. H1/H2 score the first/second paired endpoint
separately against sparse metric GT; no intermediate GT is introduced.
Hold-last reuses the initial RGB depth at both endpoints. Update spacing
$\Delta t/\Delta_d=1$ or $1/10$ means one or ten recurrent updates per
pair interval. Random-5 partitions each interval into five positive,
randomly sized segments and updates at their endpoints, always using
only observations available at the query time.
For the $1/10$ schedule, physical update intervals are $10$\,ms on DSEC,
$20$\,ms on M3ED, and approximately $6.67$\,ms on EventKitchen. All
schedules share the paired supervision endpoints, so changing update spacing
changes the recurrent trajectory while keeping scoring times fixed.
The recent event window remains fixed at $W=50$\,ms across schedules.
The interval bin and clock encoding follow the requested update step,
evaluating temporal flexibility with a consistent local event context.

\subsection{Unified Metric Depth and Spatial Compensation}
\label{sec:unified-results}
\vspace{0.05in}\noindent\textbf{One model versus dataset-specific specialists.}
Table~\ref{tab:unified} compares one joint checkpoint with three separately
trained instances of each baseline. Our event-enhanced model achieves the
best listed AbsRel, RMSE, and $\delta_1$ on all three benchmarks, reducing
AbsRel by $19.9\%$, $12.6\%$, and $30.7\%$ relative to CFRNet without
per-dataset fine-tuning. These results establish coverage of driving,
robotics, and egocentric scenes using one foundation-anchored RGB--event
model with shared weights.

\vspace{0.05in}\noindent\textbf{Spatial evidence under RGB degradation.}
Figure~\ref{fig:qual_comp} shows coherent scene layout and finer object
contours across driving, low-light robotics, and indoor scenes, with boxes
highlighting structures smoothed by specialist baselines. The examples span
nighttime and daytime DSEC driving, low-light M3ED robotics, and egocentric
EventKitchen scenes. Thin foreground structures and object boundaries remain
visible alongside coherent global depth layout, linking local event
compensation to the retained foundation representation. We further isolate
spatial compensation by applying graded RGB corruption on DSEC while leaving
events and GT unchanged (Fig.~\ref{fig:spatial_comp}). The clean-frame gain
is small ($0.56\%$), while relative AbsRel reductions reach $14.2\%$ for
blur, $9.2\%$ for darkness, and $18.3\%$ for combined corruption at maximum
severity. This supports using events to complement unreliable RGB evidence
through the gated SlowPath interface; corruption and sampling details are
in the supplementary material.

\begin{table*}[t]
    \centering
    \small
    \caption{Causal streaming with normalized update step $\Delta t/\Delta_d$:
    H1/H2 score the first/second paired endpoint without RGB refresh.
    AbsRel/RMSE$\downarrow$ and $\delta_1$ (\%)$\uparrow$; Random-5
    denotes five random update segments per interval.}
    \label{tab:streaming}
    \resizebox{\textwidth}{!}{%
    \begin{tabular}{lc|cccccc|cccccc|cccccc}
    \toprule
    & & \multicolumn{6}{c|}{DSEC}
                 & \multicolumn{6}{c|}{M3ED}
                 & \multicolumn{6}{c}{EventKitchen} \\
    \cmidrule(lr){3-8} \cmidrule(lr){9-14} \cmidrule(lr){15-20}
    & & \multicolumn{3}{c}{H1} & \multicolumn{3}{c|}{H2}
          & \multicolumn{3}{c}{H1} & \multicolumn{3}{c|}{H2}
          & \multicolumn{3}{c}{H1} & \multicolumn{3}{c}{H2} \\
    Method & Update step
    & AbsRel & RMSE (m) & $\delta_1$
    & AbsRel & RMSE (m) & $\delta_1$
    & AbsRel & RMSE (m) & $\delta_1$
    & AbsRel & RMSE (m) & $\delta_1$
    & AbsRel & RMSE (m) & $\delta_1$
    & AbsRel & RMSE (m) & $\delta_1$ \\
    \midrule
    Hold-last
    & --
    & 0.1148 & 4.297 & 89.84\%
    & 0.1429 & 5.171 & 85.73\%
    & 0.2753 & 4.261 & 71.35\%
    & 0.3000 & 4.713 & 68.79\%
    & 0.0769 & 0.124 & 89.77\%
    & 0.0912 & 0.132 & 85.22\% \\

RAMNet
& $1/10$
& 0.1998 & 5.842 & 70.72\%
& 0.2078 & 5.994 & 69.22\%
& 0.3922 & 7.126 & 37.90\%
& 0.3888 & 7.126 & 38.25\%
& 0.1930 & 0.168 & 71.18\%
& 0.1946 & 0.168 & 70.96\% \\

CFRNet
& $1/10$
& 0.1234 & 4.267 & 85.41\%
& 0.1244 & 4.285 & 85.33\%
& 0.2144 & 3.813 & \textbf{75.03\%}
& 0.2400 & 4.225 & \textbf{73.11\%}
& 0.0852 & \underline{0.131} & 93.03\%
& 0.1016 & \underline{0.143} & 90.66\% \\

Ours
& $1$
& \textbf{0.0817} & \underline{3.416} & \textbf{93.53\%}
& \textbf{0.0866} & \underline{3.569} & \underline{92.68\%}
& \textbf{0.1738} & \textbf{3.340} & 73.99\%
& \textbf{0.1780} & \textbf{3.582} & \underline{71.91\%}
& \textbf{0.0581} & 0.101 & 94.65\%
& \textbf{0.0621} & \textbf{0.112} & \textbf{92.93\%} \\

    Ours
    & $1/10$
    & 0.0863 & \textbf{3.398} & 93.34\%
    & \underline{0.0867} & \textbf{3.568} & \textbf{92.79\%}
    & \underline{0.1743} & \textbf{3.340} & \underline{74.03\%}
    & \underline{0.1782} & \underline{3.593} & 70.83\%
    & \underline{0.0589} & \textbf{0.100} & \textbf{94.97\%}
    & \underline{0.0624} & 0.113 & \underline{92.76\%} \\

Ours
& Random-5
& \underline{0.0821} & 3.431 & \underline{93.45\%}
& 0.0878 & 3.590 & 92.52\%
& 0.1750 & \underline{3.345} & 73.96\%
& 0.1792 & 3.600 & 70.92\%
& 0.0591 & 0.102 & 93.59\%
& 0.0634 & 0.114 & 92.15\% \\
    \bottomrule
    \end{tabular}}
\end{table*}

\begin{figure*}[t]
 \centering
 \includegraphics[width=\textwidth]{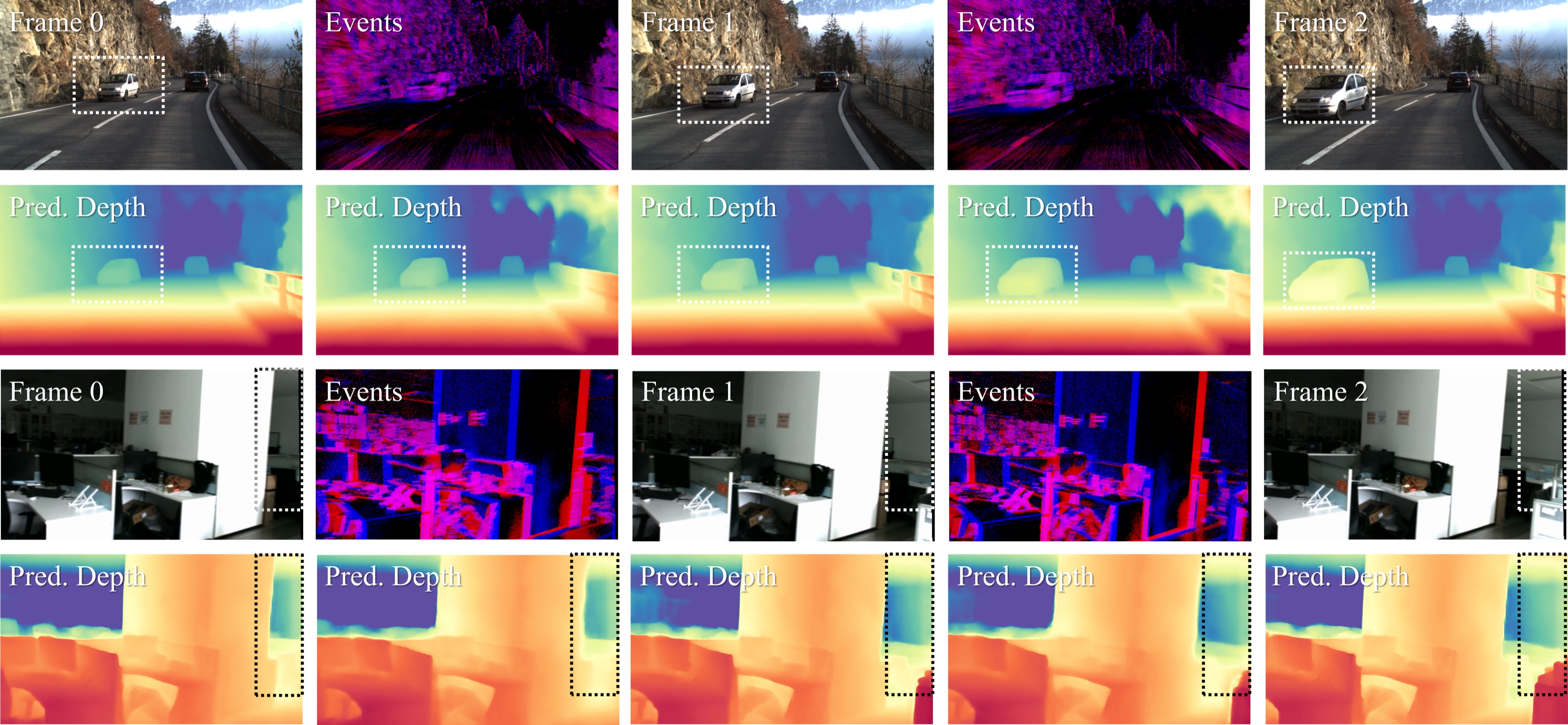}
 \caption{Inter-frame depth on DSEC (top) and a self-recorded indoor scene
 (bottom), with RGB keyframes $100$\,ms apart, FastPath updates every
 $10$\,ms, and depth shown every $50$\,ms.
 Boxes highlight an approaching car and camera rotation near a doorway.}
 \label{fig:temporal}
\end{figure*}

\subsection{Causal High-Rate Streaming}
\label{sec:streaming-results}
\vspace{0.05in}\noindent\textbf{Maintaining geometry between RGB frames.}
Under matched $1/10$-interval updates, FastPath achieves lower AbsRel than
RAMNet and CFRNet on all three datasets at both held-anchor horizons
(Table~\ref{tab:streaming}). At H2, reductions over CFRNet are $30.3\%$,
$25.8\%$, and $38.6\%$, and continued event updates also outperform
Hold-last in AbsRel.
Specifically, H2 AbsRel decreases from $0.1429$ to $0.0867$ on DSEC,
from $0.3000$ to $0.1782$ on M3ED, and from $0.0912$ to $0.0624$ on
EventKitchen. FastPath incorporates incoming events through recurrent state
updates over both intervals, while Hold-last retains the initial depth map.
The gains therefore quantify the benefit of maintaining the cached geometry
throughout the held-anchor interval. The foundation pathway supplies metric
geometry, while event updates track its evolution between RGB observations.

\vspace{0.05in}\noindent\textbf{Changing the query schedule.}
The same weights support full-interval, one-tenth-interval, and Random-5
updates. Random-5 H2 AbsRel is only $0.6$--$1.6\%$ higher than the regular
one-tenth-interval schedule across datasets. H2 AbsRel remains stable between
single-step and ten-step updates, with DSEC H1 values of $0.0817$ and
$0.0863$. These results support flexible recurrent query schedules at
deployment using a single checkpoint.

\vspace{0.05in}\noindent\textbf{Qualitative temporal evolution.}
Figure~\ref{fig:temporal} uses RGB keyframes at $0$, $100$, and $200$\,ms,
FastPath updates every $10$\,ms, and displayed depth every $50$\,ms;
intervening event columns require no additional RGB input. The DSEC example
captures an approaching car, while the indoor example follows the changing
view near a doorway under camera rotation, including between RGB frames.

\subsection{Camera Transfer and Deployment Flexibility}
\label{sec:operating-conditions}
\vspace{0.05in}\noindent\textbf{Unseen-camera deployment.}
The indoor recording in Fig.~\ref{fig:temporal} uses a DVSLume event camera
and an MV-CU013-80UC RGB camera. We directly apply the checkpoint jointly
trained on DSEC, M3ED, and EventKitchen without training on this recording.
This qualitatively demonstrates zero-shot generalization of the
anchor-and-update interface to an unseen RGB--event camera pair.

\vspace{0.05in}\noindent\textbf{Measured inference latency.}
On an RTX 4090 with TensorRT FP32, the measured compute-pipeline latencies
are $33.45$\,ms for SlowPath and $12.94$\,ms for FastPath, including the
shared decoder and depth head and excluding data I/O.
The inter-frame execution path comprises the $1.328$M-parameter event
encoder/updater and $9.844$M-parameter shared decoder, totaling about
$11.2$M parameters. Confining the RGB transformer to anchor refreshes keeps
event-driven queries in a compact convolutional path and allows RGB and
depth-query rates to be configured for the available compute.

\begin{table*}[t]
 \centering
\begin{minipage}[t]{0.48\textwidth}
 \centering
 \caption{SlowPath ablations on DSEC using the unified configuration;
 AbsRel$\downarrow$ is reported for clean and degraded RGB.
 The $L_0$ variant uses bottleneck-only injection; degradation details are
 in the supplementary material.}
 \label{tab:ablations}
 \label{tab:slowpath-ablations}
 \centering\scriptsize
 \resizebox{\linewidth}{!}{%
 \begin{tabular}{lcc}
 \toprule
 SlowPath variant & Clean AbsRel & Degraded AbsRel\\
 \midrule
 Full SlowPath (RGB+Event) & \textbf{0.0800} & \textbf{0.0944}\\
 pre-decoder injection ($L0$) & 0.0810 & 0.0952\\
 Without RGB-quality cues & 0.0808 & \underline{0.0948}\\
 Without spatial support & \underline{0.0806} & 0.0949\\
 Without joint count normalization & 0.0815 & 0.0983\\
 \bottomrule
 \end{tabular}}
\end{minipage}
\hfill
\begin{minipage}[t]{0.48\textwidth}
 \centering
 \caption{FastPath ablations on DSEC using the unified model configuration
 and $\Delta t/\Delta_d=1/10$ updates.
 Endpoint AbsRel$\downarrow$ is evaluated after holding the anchor for
 one (H1) or two (H2) RGB intervals.}
 \label{tab:fastpath-ablations}
 \centering\scriptsize
 \resizebox{\linewidth}{!}{%
 \begin{tabular}{lcc}
 \toprule
 FastPath variant & H1 AbsRel & H2 AbsRel\\
 \midrule
 Full updater & \textbf{0.0863} & \textbf{0.0867}\\
 Direct feature prediction & 0.1475 & 0.1626\\
 Coarse-state update only & 0.0897 & \underline{0.0901}\\
 Without cross-path consistency & \underline{0.0891} & 0.0909\\
 \bottomrule
 \end{tabular}}
\end{minipage}
\end{table*}

\subsection{Ablations and Mechanism Analysis}
\label{sec:ablations}
All ablations use DSEC and the unified training configuration, with matched
initialization and budgets. SlowPath evaluates clean/degraded RGB;
FastPath scores H1/H2 with $1/10$-interval updates.

\vspace{0.05in}\noindent\textbf{Spatial correction.}
Table~\ref{tab:slowpath-ablations} shows that fine decoder-stage injection
outperforms bottleneck-only ($L_0$) injection. RGB-quality cues and spatial
support provide modest gains, while removing joint count normalization has
the largest listed effect: degraded AbsRel increases by $4.1\%$. This links
the spatial compensation mechanism to both RGB reliability and event-activity
normalization; the Degraded protocol is detailed in the supplementary material.

\vspace{0.05in}\noindent\textbf{Temporal maintenance.}
Table~\ref{tab:fastpath-ablations} keeps anchor inputs and the shared decoder
when replacing residual evolution with direct feature prediction. Residual
updates reduce H1/H2 errors by $41.5\%/46.7\%$, supporting prediction of
geometry changes rather than reconstruction of complete states. Coarse-only
updates are worse than multi-scale updates; removing cross-path consistency
increases H2 error by $4.8\%$, supporting schedule-consistent training over
longer event-only rollouts.

\section{Conclusion}
\label{sec:conclusion}
We presented a unified RGB--event framework for maintaining pretrained
metric geometry in streaming scenes. SlowPath uses RGB foundation features
to establish geometry anchors and event residuals to compensate for degraded
visual evidence; FastPath recurrently updates their multi-scale state
between RGB frames. A shared metric decoder unifies spatial correction and
temporal evolution. Joint event normalization, physical-time conditioning,
and cross-rate consistency support heterogeneous cameras and query schedules.
One checkpoint outperforms dataset-specific specialists on DSEC, M3ED, and
EventKitchen, improves robustness to RGB degradation, and lowers inter-frame
AbsRel over RGB--event baselines under regular and irregular updates.
Self-recorded data further illustrate zero-shot transfer to an unseen
camera pair.

\clearpage
\section*{LLM Usage Statement}
We used OpenAI Codex to assist with code development and review, and with
language polishing of the manuscript. The authors reviewed the AI-assisted
code and text and take responsibility for the final content of this work.


{
    \small
    \bibliographystyle{ieeenat_fullname_unsorted}
    \bibliography{references}

@article{yang2024depth,
  title={Depth anything v2},
  author={Yang, Lihe and Kang, Bingyi and Huang, Zilong and Zhao, Zhen and Xu, Xiaogang and Feng, Jiashi and Zhao, Hengshuang},
  journal={Advances in neural information processing systems},
  volume={37},
  pages={21875--21911},
  year={2024}
}

@inproceedings{piccinelli2024unidepth,
  title={Unidepth: Universal monocular metric depth estimation},
  author={Piccinelli, Luigi and Yang, Yung-Hsu and Sakaridis, Christos and Segu, Mattia and Li, Siyuan and Van Gool, Luc and Yu, Fisher},
  booktitle={2024 IEEE/CVF Conference on Computer Vision and Pattern Recognition (CVPR)},
  pages={10106--10116},
  year={2024},
  organization={IEEE}
}

@inproceedings{wang2025moge,
  title={Moge: Unlocking accurate monocular geometry estimation for open-domain images with optimal training supervision},
  author={Wang, Ruicheng and Xu, Sicheng and Dai, Cassie and Xiang, Jianfeng and Deng, Yu and Tong, Xin and Yang, Jiaolong},
  booktitle={2025 IEEE/CVF Conference on Computer Vision and Pattern Recognition (CVPR)},
  pages={5261--5271},
  year={2025},
  organization={IEEE}
}

@article{wang2026moge,
  title={Moge-2: Accurate monocular geometry with metric scale and sharp details},
  author={Wang, Ruicheng and Xu, Sicheng and Dong, Yue and Deng, Yu and Xiang, Jianfeng and Lv, Zelong and Sun, Guangzhong and Tong, Xin and Yang, Jiaolong},
  journal={Advances in Neural Information Processing Systems},
  volume={38},
  pages={35928--35959},
  year={2026}
}

@inproceedings{liu2026foundationgeo,
  title={Foundationgeo: Learning spatial pixel-wise fields for monocular metric geometry},
  author={Liu, Muxin and Lyu, Xiaoyang and Ren, Tianhe and Dai, Peng and Wu, Xiaoshan and Zhang, Zhiyue and Zhang, Jiaqi and Lin, Jiehong and Shi, Shaoshuai and Qi, Xiaojuan},
  booktitle={European Conference on Computer Vision},
  pages={353--371},
  year={2026},
  organization={Springer}
}

@inproceedings{chen2025video,
  title={Video depth anything: Consistent depth estimation for super-long videos},
  author={Chen, Sili and Guo, Hengkai and Zhu, Shengnan and Zhang, Feihu and Huang, Zilong and Feng, Jiashi and Kang, Bingyi},
  booktitle={2025 IEEE/CVF Conference on Computer Vision and Pattern Recognition (CVPR)},
  pages={22831--22840},
  year={2025},
  organization={IEEE}
}

@inproceedings{lyu2026stabilizing,
  title={Stabilizing streaming video geometry via dynamic feature normalization},
  author={Lyu, Xiaoyang and Liu, Muxin and Wu, Xiaoshan and Wang, Ruicheng and Huang, Yi-Hua and Sun, Yang-Tian and Shi, Shaoshuai and Qi, Xiaojuan},
  booktitle={Proceedings of the IEEE/CVF Conference on Computer Vision and Pattern Recognition},
  pages={7577--7587},
  year={2026}
}

@article{ma2026asyncmde,
  title={AsyncMDE: Real-Time Monocular Depth Estimation via Asynchronous Spatial Memory},
  author={Ma, Lianjie and Li, Yuquan and Jiang, Bingzheng and Zhong, Ziming and Ding, Han and Zhu, Lijun},
  journal={arXiv preprint arXiv:2603.10438},
  year={2026}
}

@inproceedings{hidalgo2020learning,
  title={Learning monocular dense depth from events},
  author={Hidalgo-Carri{\'o}, Javier and Gehrig, Daniel and Scaramuzza, Davide},
  booktitle={2020 International Conference on 3D Vision (3DV)},
  pages={534--542},
  year={2020},
  organization={IEEE}
}

@article{liu2024event,
  title={Event-based monocular depth estimation with recurrent transformers},
  author={Liu, Xu and Li, Jianing and Shi, Jinqiao and Fan, Xiaopeng and Tian, Yonghong and Zhao, Debin},
  journal={IEEE Transactions on Circuits and Systems for Video Technology},
  volume={34},
  number={8},
  pages={7417--7429},
  year={2024},
  publisher={IEEE}
}

@inproceedings{bartolomei2025depth,
  title={Depth anyevent: A cross-modal distillation paradigm for event-based monocular depth estimation},
  author={Bartolomei, Luca and Mannocci, Enrico and Tosi, Fabio and Poggi, Matteo and Mattoccia, Stefano},
  booktitle={2025 IEEE/CVF International Conference on Computer Vision (ICCV)},
  pages={19669--19678},
  year={2025},
  organization={IEEE}
}

@inproceedings{zhu2025depth,
  title={Depth any event stream: Enhancing event-based monocular depth estimation via dense-to-sparse distillation},
  author={Zhu, Jinjing and Pan, Tianbo and Cao, Zidong and Liu, Yexin and Kwok, James T and Xiong, Hui},
  booktitle={2025 IEEE/CVF International Conference on Computer Vision (ICCV)},
  pages={5146--5155},
  year={2025},
  organization={IEEE}
}

@article{chen2026scaling,
  title={Scaling Dense Event-Stream Pretraining from Visual Foundation Models},
  author={Chen, Zhiwen and Hou, Junhui and Zhu, Zhiyu and Wu, Jinjian and Shi, Guangming},
  journal={arXiv preprint arXiv:2603.03969},
  year={2026}
}

@inproceedings{sun2025fuse,
  title={FUSE: Label-Free Image-Event Joint Monocular Depth Estimation via Frequency-Decoupled Alignment and Degradation-Robust Fusion},
  author={Sun, Pihai and Jiang, Junjun and Yao, Yuanqi and Chen, Youyu and Zhao, Wenbo and Jiang, Kui and Liu, Xianming},
  booktitle={2025 IEEE/RSJ International Conference on Intelligent Robots and Systems (IROS)},
  pages={17231--17238},
  year={2025},
  organization={IEEE}
}

@article{gehrig2021combining,
  title={Combining events and frames using recurrent asynchronous multimodal networks for monocular depth prediction},
  author={Gehrig, Daniel and R{\"u}egg, Michelle and Gehrig, Mathias and Hidalgo-Carri{\'o}, Javier and Scaramuzza, Davide},
  journal={IEEE Robotics and Automation Letters},
  volume={6},
  number={2},
  pages={2822--2829},
  year={2021},
  publisher={IEEE}
}

@article{gehrig2021dsec,
  title={Dsec: A stereo event camera dataset for driving scenarios},
  author={Gehrig, Mathias and Aarents, Willem and Gehrig, Daniel and Scaramuzza, Davide},
  journal={IEEE Robotics and Automation Letters},
  volume={6},
  number={3},
  pages={4947--4954},
  year={2021},
  publisher={IEEE}
}

@inproceedings{chaney2023m3ed,
  title={M3ed: Multi-robot, multi-sensor, multi-environment event dataset},
  author={Chaney, Kenneth and Cladera, Fernando and Wang, Ziyun and Bisulco, Anthony and Hsieh, M Ani and Korpela, Christopher and Kumar, Vijay and Taylor, Camillo J and Daniilidis, Kostas},
  booktitle={2023 IEEE/CVF conference on computer vision and pattern recognition workshops (CVPRW)},
  pages={4016--4023},
  year={2023},
  organization={IEEE}
}

@inproceedings{feng2026cooking,
  title={Cooking beyond Frames: A Stereo Event Camera Dataset in the Kitchen},
  author={Feng, Chengming and Araghi, Hesam and Zheng, Liming and Dupeyroux, Julien and Zhang, Xucong and van Gemert, Jan and T{\"o}men, Nergis},
  booktitle={European Conference on Computer Vision},
  pages={641--660},
  year={2026},
  organization={Springer}
}

@inproceedings{pan2024srfnet,
  title={Srfnet: Monocular depth estimation with fine-grained structure via spatial reliability-oriented fusion of frames and events},
  author={Pan, Tianbo and Cao, Zidong and Wang, Lin},
  booktitle={2024 IEEE International Conference on Robotics and Automation (ICRA)},
  pages={10695--10702},
  year={2024},
  organization={IEEE}
}

@inproceedings{devulapally2024multi,
  title={Multi-modal fusion of event and rgb for monocular depth estimation using a unified transformer-based architecture},
  author={Devulapally, Anusha and Khan, Md Fahim Faysal and Advani, Siddharth and Narayanan, Vijaykrishnan},
  booktitle={2024 IEEE/CVF Conference on Computer Vision and Pattern Recognition Workshops (CVPRW)},
  pages={2081--2089},
  year={2024},
  organization={IEEE}
}

@inproceedings{liu2026depth,
  title={Depth Hypothesis Guided Iterative Refinement for Event-Image Monocular Depth Estimation},
  author={Liu, Daikun and Wang, Teng and Sun, Changyin},
  booktitle={Proceedings of the IEEE/CVF Conference on Computer Vision and Pattern Recognition},
  pages={29504--29513},
  year={2026}
}

@inproceedings{jing2026aimdepth,
  title={AIMDepth: Asymmetric Image-Event Mamba for Monocular Depth Estimation},
  author={Jing, Luoxi and Shi, Dianxi and Cao, Yushe and Wang, Yuanze and Zhang, Junze and Cui, Yuning and Wang, Mengzhu},
  booktitle={Proceedings of the IEEE/CVF Conference on Computer Vision and Pattern Recognition},
  pages={8033--8044},
  year={2026}
}

@inproceedings{hamaguchi2023hierarchical,
  title={Hierarchical neural memory network for low latency event processing},
  author={Hamaguchi, Ryuhei and Furukawa, Yasutaka and Onishi, Masaki and Sakurada, Ken},
  booktitle={2023 IEEE/CVF Conference on Computer Vision and Pattern Recognition (CVPR)},
  pages={22867--22876},
  year={2023},
  organization={IEEE}
}

@inproceedings{li2025asynchronous,
  title={Asynchronous collaborative graph representation for frames and events},
  author={Li, Dianze and Li, Jianing and Liu, Xu and Fan, Xiaopeng and Tian, Yonghong},
  booktitle={2025 IEEE/CVF Conference on Computer Vision and Pattern Recognition (CVPR)},
  pages={1655--1666},
  year={2025},
  organization={IEEE}
}

@article{liu2025high,
  title={High-rate monocular depth estimation via cross frame-rate collaboration of frames and events},
  author={Liu, Xu and Fan, Xiaopeng and Li, Jianing and Li, Dianze and Zhang, Wei and Ma, Zhengyu and Tian, Yonghong},
  journal={International Journal of Computer Vision},
  volume={133},
  number={10},
  pages={7332--7351},
  year={2025},
  publisher={Springer}
}

@inproceedings{feichtenhofer2019slowfast,
  title={Slowfast networks for video recognition},
  author={Feichtenhofer, Christoph and Fan, Haoqi and Malik, Jitendra and He, Kaiming},
  booktitle={2019 IEEE/CVF international conference on computer vision (ICCV)},
  pages={6201--6210},
  year={2019},
  organization={IEEE}
}

@inproceedings{ma2024timelens,
  title={Timelens-xl: Real-time event-based video frame interpolation with large motion},
  author={Ma, Yongrui and Guo, Shi and Chen, Yutian and Xue, Tianfan and Gu, Jinwei},
  booktitle={European Conference on Computer Vision},
  pages={178--194},
  year={2024},
  organization={Springer}
}

@inproceedings{zhang2025hafunet,
  title={HAFUNet: a hierarchical attention fusion network for monocular depth estimation integrating event and frame data},
  author={Zhang, Siyuan and Wang, Xiaoping and Li, Jiang and Feng, Weibin and Zhan, Xin and Huang, Hongzhi},
  booktitle={Proceedings of the 33rd ACM International Conference on Multimedia},
  pages={1395--1403},
  year={2025}
}

@inproceedings{messikommer2023data,
  title={Data-driven feature tracking for event cameras},
  author={Messikommer, Nico and Fang, Carter and Gehrig, Mathias and Scaramuzza, Davide},
  booktitle={2023 IEEE/CVF Conference on Computer Vision and Pattern Recognition (CVPR)},
  pages={5642--5651},
  year={2023},
  organization={IEEE}
}

@inproceedings{wofk2019fastdepth,
  title={Fastdepth: Fast monocular depth estimation on embedded systems},
  author={Wofk, Diana and Ma, Fangchang and Yang, Tien-Ju and Karaman, Sertac and Sze, Vivienne},
  booktitle={2019 International Conference on Robotics and Automation (ICRA)},
  pages={6101--6108},
  year={2019},
  organization={IEEE}
}

@article{gallego2020event,
  title={Event-based vision: A survey},
  author={Gallego, Guillermo and Delbr{\"u}ck, Tobi and Orchard, Garrick and Bartolozzi, Chiara and Taba, Brian and Censi, Andrea and Leutenegger, Stefan and Davison, Andrew J and Conradt, J{\"o}rg and Daniilidis, Kostas and others},
  journal={IEEE transactions on pattern analysis and machine intelligence},
  volume={44},
  number={1},
  pages={154--180},
  year={2020},
  publisher={IEEE}
}

@inproceedings{wu2026lifr,
  title={LiFR-Seg: Anytime High-Frame-Rate Segmentation via Event-Guided Propagation},
  author={Wu, Xiaoshan and Lyu, Xiaoyang and Yu, Yifei and Wang, Bo and Wang, Zhongrui and Qi, Xiaojuan},
  booktitle={The Fourteenth International Conference on Learning Representations},
  year={2026}
}

@article{wan2026lifr,
  title={LiFR v2: Completion-Augmented Event Propagation for High-Rate Dense Prediction},
  author={Wan, Tao and Wu, Xiaoshan and Yu, Yifei and Wang, Bo and Lyu, Xiaoyang and Liu, Muxin and Pan, Aoxuan and Wang, Zhongrui and Qi, Xiaojuan},
  journal={arXiv preprint arXiv:2609.25803},
  year={2026}
}
}

\end{document}